\documentclass{article}
\usepackage[final, dblblindworkshop]{neurips_2026}
\workshoptitle{Foundation Models for Temporal Systems: From Forecasting to World Modeling}
\usepackage[utf8]{inputenc}
\usepackage[T1]{fontenc}
\usepackage{hyperref}
\usepackage{booktabs}
\usepackage{multirow}
\usepackage{amsmath,amssymb}
\usepackage{microtype}
\usepackage{graphicx}
\usepackage{float}

\title{Where Does Neural Ocean Emulator Error Live?\\A Depth-Resolved Decomposition}

\author{%
  Manjaree Binjolkar \\
  Princeton University \\
  \And
  Mayuree Binjolkar \\
  Independent Researcher \\
}

\begin{document}
\maketitle

\begin{abstract}
Neural ocean emulators can generate large ensembles for climate studies at a fraction of the cost of numerical models, but their skill degrades with depth over multi-year rollouts.  Prior work on the Samudra emulators identifies two failure modes, variance collapse and imprinting artifacts, without quantifying their relative contribution to total error.  We apply the Murphy (1988) decomposition, which partitions MSE exactly into bias, amplitude, and correlation terms, to 8.2-year rollouts of Samudra~1 (two input configurations, five seeds each) and Samudra~2 (one checkpoint) at each of 19 depth levels.  We evaluate temporal anomalies with each field's own climatology removed so that the amplitude term isolates temporal variance.  Below the thermocline, correlation with the reference drops to $\rho \in [-0.01, 0.37]$ and the correlation term accounts for 81 to 100 percent of MSE at 375, 1050, and 3100~m (55 and 68 percent at 6000~m for \texttt{thermo+dyn} and \texttt{v2}): the emulators produce variability of roughly the right magnitude, but it does not track the reference. The amplitude term is secondary, and whether the emulator appears under- or over-dispersed depends on spatial weighting.  At 3100~m the tracer-only model's pooled $\sigma_f/\sigma_o$ is 0.76, suggesting under-dispersion, yet in seed~1, 67 percent of ocean area is locally over-dispersed.  Velocity inputs improve skill between 375 and 1050~m but degrade it below, raising $\sigma_f/\sigma_o$ to 3.3 at 6000~m. The Samudra~2 loss reweighting over-disperses at every depth below 105~m without a consistent gain in correlation.  Per-cell mean bias accounts for 34 to 76 percent of MSE relative to the reference climatology, comparable to the correlation term.
\end{abstract}

\section{Introduction}

Ocean emulators trained on the output of general circulation models offer a path to large ensembles, rapid sensitivity experiments, and coupled climate studies at a fraction of the computational cost of the parent model~\citep{samudra1,samudra2}.  For these applications to be reliable, the emulator must reproduce not only the mean ocean state but also the spatial structure and amplitude of variability at each depth. A negative $R^2$ at depth signals that the emulator is less skillful than climatology, but it does not distinguish whether the mean has drifted, whether variability has collapsed or grown, or whether variability is the right size but does not track the reference.

\citet{samudra1} and \citet{samudra2} identify two distinct failure modes in the deep ocean.  The first, variance collapse, describes a loss of temporal variability in the emulator relative to the reference. The second, imprinting, describes the leaking of velocity-field patterns into tracer fields, producing spurious spatial structure. \citet{samudra1} additionally report that the velocity-coupled configuration over-predicts variability at depth, while the tracer-only configuration has less than half the reference variability at 775~m. These observations suggest opposite amplitude errors in different configurations, but neither paper quantifies how much of the total error each mechanism explains.

Murphy's decomposition~\citep{murphy1988skill} provides an exact partition of MSE into bias, amplitude, and correlation terms.  The amplitude and correlation terms correspond to the axes of a Taylor diagram~\citep{taylor2001diagram}, with the advantage that Eq.~\ref{eq:decomp} is an additive budget.  The decomposition is standard in forecast verification and hydrology~\citep{gupta2009decomposition} but has not, to our knowledge, been applied to neural-emulator rollouts resolved by depth.

The same evaluation problem arises for autoregressive and foundation models of dynamical systems: one-step error says little about multi-year rollouts, and a single MSE or $R^2$ can hide which failure mode a model has.  Here we apply this decomposition to rollouts of the Samudra family at every depth level, across eleven independently trained models and three anomaly definitions, to quantify how much of the deep-ocean error is mean bias, how much is wrong amplitude, and how much is decorrelation from the reference.  We find that decorrelation dominates the anomaly error below the thermocline, that per-cell mean bias is a comparable contributor to total error, that collapse and over-dispersion coexist spatially within a single model, and that velocity inputs and loss reweighting both change amplitude without improving correlation.  Our empirical claims are specific to Samudra emulating OM4.

\section{Setup}
\label{sec:setup}

\paragraph{Reference.}
OM4 is the ocean component of GFDL CM4 at $1^\circ$ with 19 levels (2.5 to 6000~m), forced with JRA-55-do reanalysis.  It is deterministic, so all error is the emulator's.

\paragraph{Emulator.}
Samudra~1~\citep{samudra1} is a 135M-parameter ConvNeXt U-Net that maps two consecutive ocean states and atmospheric forcing to the next two states ($\Delta t = 5$~days), trained on OM4 output from 1975-01-03 to 2014-09-20.  \texttt{thermo} (5 seeds) takes $(\theta, S, \eta)$ as inputs; \texttt{thermo+dyn} (5 seeds) adds $(u,v)$.  Samudra~2~\citep{samudra2}, denoted \texttt{v2}, uses wider channels ($[280, 380, 480, 520]$ vs.\ $[200, 250, 300, 400]$) and a loss $\mathcal{L} = \sum_c \lambda_c\,\text{MSE}_c$ where $\lambda_c$ is an exponential moving average of $1/\text{MSE}_c$, clamped so that $\max_c \lambda_c \le 20\,\min_c \lambda_c$.  One $1^\circ$ checkpoint is available.  All eleven rollouts start from the OM4 state on 2014-09-30 and run $T=598$ steps (8.2~years).  We evaluate potential temperature.

\paragraph{Depth and timescale.}
The area-weighted e-folding decorrelation time of OM4 temperature rises from 70~days at the surface to 135~days at 375~m, plateaus at 125 to 135~days through 3100~m, and rises to 470~days at 6000~m (Appendix Figure~\ref{fig:decorr}).  Below the mixed layer, variability is set by slow advection and convection rather than direct atmospheric forcing.

\section{Method}
\label{sec:method}

\paragraph{Decomposition.}
At one depth level, let $\{(f_{t,i},\, o_{t,i})\}$ be the forecast and reference over time steps $t \in \{1,\dots,T\}$ and ocean cells $i$ with area weights $w_i$.  With weighted means $\bar{f}$, $\bar{o}$, standard deviations $\sigma_f$, $\sigma_o$, and correlation $\rho$ computed over the joint $(t,i)$ sample,
\begin{equation}
  \text{MSE}
  \;=\;
  \underbrace{(\bar{f}-\bar{o})^{2}}_{\text{bias}}
  \;+\;
  \underbrace{(\sigma_f - \sigma_o)^{2}}_{\text{amplitude}}
  \;+\;
  \underbrace{2\,\sigma_f\,\sigma_o\,(1-\rho)}_{\text{correlation}}\,.
  \label{eq:decomp}
\end{equation}
The identity is exact~\citep{murphy1988skill}; we verify closure to $10^{-6}$ relative at every level.  We refer to $\sigma_f/\sigma_o$ as the variance ratio: below one indicates under-dispersion, above one over-dispersion.

\paragraph{Three anomaly definitions.}
\textbf{(a)~Full field:} $\sigma_o$ includes the climatological spatial pattern; $R^2 > 0.98$ everywhere (Appendix Table~\ref{tab:full}).
\textbf{(b)~Reference-climatology anomaly:} we subtract the OM4 time-mean at each cell from both fields; the forecast anomaly retains the emulator's per-cell bias.
\textbf{(c)~Own-climatology anomaly:} we subtract each field's own time-mean per cell, so the bias term vanishes and $\sigma_f/\sigma_o$ is a ratio of temporal standard deviations.  This is the clean test of collapse versus over-dispersion, and our primary result.  The gap $\text{MSE}_{(b)} - \text{MSE}_{(c)}$ is exactly the area-weighted mean squared per-cell bias (Appendix Table~\ref{tab:threeway}).

\paragraph{Per-cell diagnostic.}
The pooled $\sigma_f/\sigma_o$ is variance weighted: high-variance cells dominate.  We also compute $r_i = \log_{10}\bigl(\text{Var}_t(f_i)/\text{Var}_t(o_i)\bigr)$ at each cell and report the area-weighted fraction with $r_i < 0$ (local collapse).

\section{Results}
\label{sec:results}

\begin{figure}[t]\centering
\includegraphics[width=\linewidth]{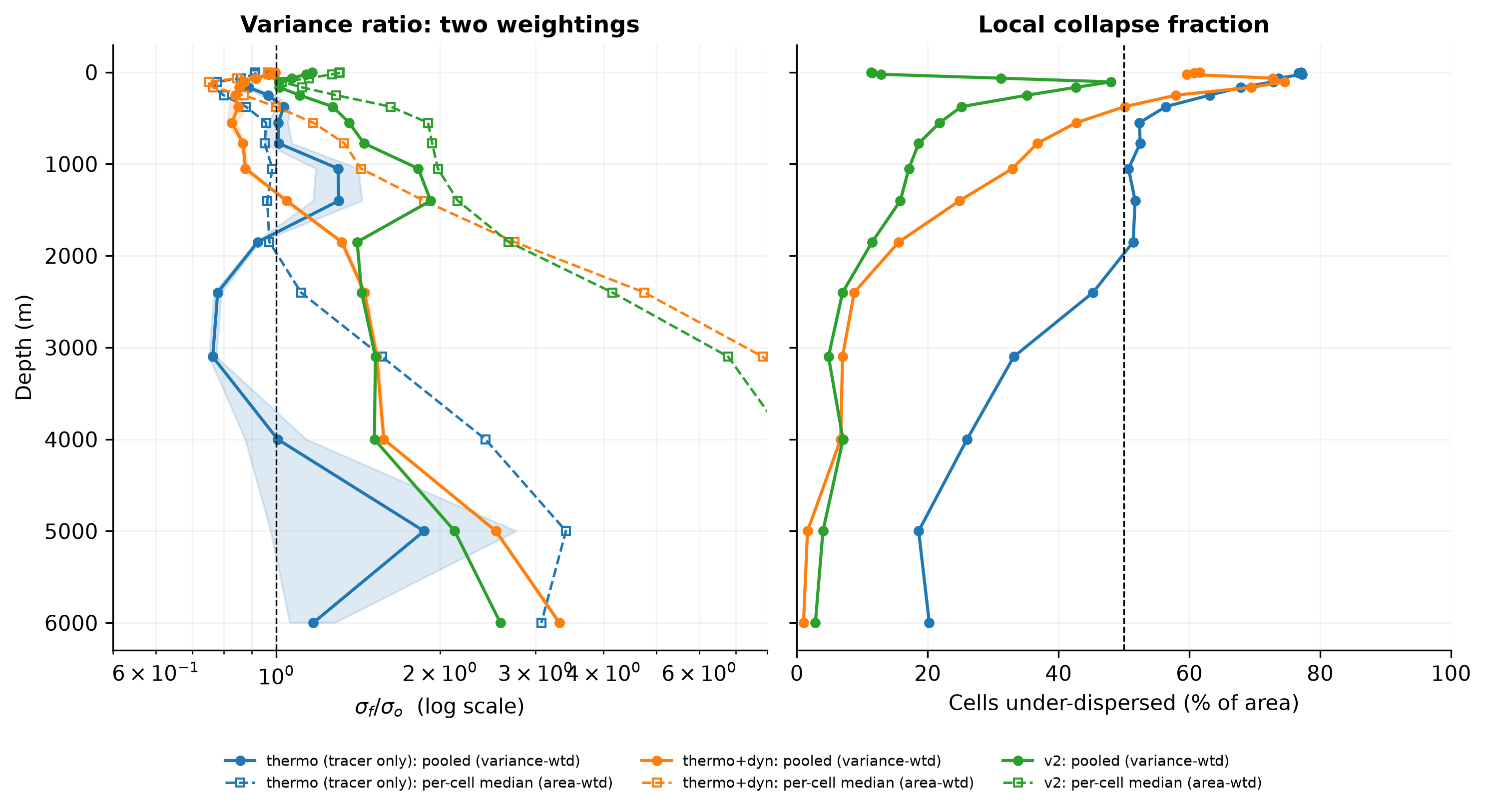}
\caption{Left: variance ratio by depth under two spatial weightings. Solid lines: pooled $\sigma_f/\sigma_o$ (variance-weighted, dominated by high-variance cells).  Dashed lines: area-weighted per-cell median variance ratio, $10^{\,\mathrm{median}(r_i)}$.  The two diverge for \texttt{thermo} below 375~m.  Right: fraction of ocean area where local temporal variance of the forecast is smaller than the reference.}
\label{fig:weighting}
\end{figure}

\paragraph{Collapse and over-dispersion coexist within the same model.} For the tracer-only model at 375 and 1050~m, roughly half the ocean area has less temporal variance than the reference and the other half has more (Appendix Table~\ref{tab:cells}).  At 3100~m, the pooled $\sigma_f/\sigma_o$ is 0.76 (Table~\ref{tab:own}), which would indicate collapse, yet only 33 percent of cells collapse (seed~1); the area-weighted per-cell median of $r_i$ is $+0.20$.  The pooled ratio is dominated by the few high-variance deep-convection sites (Labrador Sea, Weddell Sea) where the emulator under-predicts variability.  In the quiescent interior, which covers most of the ocean area, the emulator over-predicts. This resolves an apparent tension in the literature.  \citet{samudra1} report low global-mean variability at 775~m for the tracer-only model, which reflects the variance-weighted view.  \citet{samudra2} describe imprinting artifacts in spatial maps, which reflects the area-weighted view.  Both are accurate descriptions of the same model under different spatial weightings (Figure~\ref{fig:weighting}).

\paragraph{Decorrelation dominates the anomaly error below the thermocline.} Table~\ref{tab:own} reports the own-climatology decomposition.  At 105~m all configurations track OM4 anomalies with $\rho \approx 0.77$. From 375~m downward, $\rho$ falls to between $-0.01$ and 0.37, and the correlation term accounts for 81 to 100 percent of MSE at 375, 1050, and 3100~m; the share is lower near the bottom, and at 6000~m it is 55 percent for \texttt{thermo+dyn} (45 percent amplitude) and 68 percent for \texttt{v2} (33 percent amplitude).  The emulators therefore produce roughly the right amount of deep temporal variability, but it does not track the reference.  The amplitude error, whether collapse or over-dispersion, is a second-order contribution to the anomaly error at most depths.  This dominance is specific to anomaly error: relative to the reference climatology, per-cell mean bias accounts for 34 to 76 percent of MSE and is comparable to the correlation term (Appendix Tables~\ref{tab:bias} and~\ref{tab:threeway}).

\begin{table}[t]
\centering\small
\setlength{\tabcolsep}{4pt}
\begin{tabular}{@{}ll rr rr r@{}}
\toprule
Depth & Config & Amp\,\% & Corr\,\% & $\sigma_f/\sigma_o$ & $\rho$ & $R^2$ \\
\midrule
\multirow{3}{*}{105~m}
  & thermo     & $4.4{\scriptstyle\pm0.6}$ & $95.6{\scriptstyle\pm0.6}$
    & $0.87{\scriptstyle\pm.01}$ & $.78$ & $+0.61$ \\
  & thermo+dyn & $3.8{\scriptstyle\pm0.2}$ & $96.2{\scriptstyle\pm0.2}$
    & $0.88{\scriptstyle\pm.00}$ & $.77$ & $+0.59$ \\
  & v2         & $0.0$ & $100.0$ & $1.01$ & $.77$ & $+0.53$ \\
\midrule
\multirow{3}{*}{375~m}
  & thermo     & $0.1{\scriptstyle\pm0.1}$ & $99.9{\scriptstyle\pm0.1}$
    & $1.03{\scriptstyle\pm.03}$ & $.32$ & $-0.41$ \\
  & thermo+dyn & $2.2{\scriptstyle\pm0.8}$ & $97.8{\scriptstyle\pm0.8}$
    & $0.85{\scriptstyle\pm.03}$ & $.37$ & $-0.10$ \\
  & v2         & $4.1$ & $95.9$ & $1.27$ & $.32$ & $-0.79$ \\
\midrule
\multirow{3}{*}{1050~m}
  & thermo     & $4.3{\scriptstyle\pm2.5}$ & $95.7{\scriptstyle\pm2.5}$
    & $1.30{\scriptstyle\pm.12}$ & $.19$ & $-1.21$ \\
  & thermo+dyn & $1.1{\scriptstyle\pm0.1}$ & $98.9{\scriptstyle\pm0.1}$
    & $0.88{\scriptstyle\pm.01}$ & $.21$ & $-0.40$ \\
  & v2         & $18.7$ & $81.3$ & $1.82$ & $.19$ & $-2.63$ \\
\midrule
\multirow{3}{*}{3100~m}
  & thermo     & $4.5{\scriptstyle\pm0.5}$ & $95.5{\scriptstyle\pm0.5}$
    & $0.76{\scriptstyle\pm.01}$ & $.23$ & $-0.24$ \\
  & thermo+dyn & $9.2{\scriptstyle\pm0.4}$ & $90.8{\scriptstyle\pm0.4}$
    & $1.53{\scriptstyle\pm.01}$ & $.09$ & $-2.06$ \\
  & v2         & $9.4$ & $90.6$ & $1.52$ & $.14$ & $-1.89$ \\
\midrule
\multirow{3}{*}{6000~m}
  & thermo     & $1.6{\scriptstyle\pm1.9}$ & $98.4{\scriptstyle\pm1.9}$
    & $1.17{\scriptstyle\pm.11}$ & $.09$ & $-1.17$ \\
  & thermo+dyn & $45.1{\scriptstyle\pm0.7}$ & $54.9{\scriptstyle\pm0.7}$
    & $3.32{\scriptstyle\pm.02}$ & $.01$ & $-10.9$ \\
  & v2         & $32.5$ & $67.5$ & $2.58$ & $-.01$ & $-6.7$ \\
\bottomrule
\end{tabular}
\caption{Own-climatology decomposition (definition~c) at five depths.
Bias is zero by construction and omitted.  \texttt{thermo} and
\texttt{thermo+dyn}: mean $\pm$ std over 5 seeds; $\rho$ std is below
0.03 at every depth. \texttt{v2}: 1 checkpoint. Full profiles in Appendix Figures~\ref{fig:decomp} and~\ref{fig:extra}.}
\label{tab:own}
\end{table}

\paragraph{Velocity inputs improve intermediate-depth skill and
degrade abyssal skill.} At 375 and 1050~m, adding velocity channels lowers MSE and raises $R^2$ ($-0.41 \to -0.10$ at 375~m; $-1.21 \to -0.40$ at 1050~m), consistent with the dynamical information helping the emulator resolve thermocline variability.  Below 1850~m the effect reverses: $\sigma_f/\sigma_o$ rises to 1.53 at 3100~m and 3.32 at 6000~m, while $\rho$ drops to 0.09 and 0.01.  The local collapse fraction falls to 7 percent at 3100~m (Appendix Table~\ref{tab:cells}).  Deep velocity variability, which the network receives as input but cannot usefully predict at these timescales, appears to leak into the temperature field as spatially incoherent noise.  This is consistent with the imprinting described by~\citet{samudra2} and with evidence that MSE-trained ocean emulators develop spurious temperature-velocity correlations~\citep{agarwal2026correlation}.

\texttt{v2} has $\sigma_f/\sigma_o > 1.2$ at every level from 375~m down and the lowest $R^2$ of the three configurations at most depths.  We cannot separate the wider backbone from the loss with the one checkpoint available.

\section{Discussion and Limitations}
\label{sec:disc}

The decomposition reveals that three methodological choices shape which failure mode an evaluation reports: (1)~whether anomalies are defined relative to the reference or the forecast's own climatology, (2)~whether variance is pooled or computed per cell, and (3)~whether cells are weighted by area or by variance.  The two Samudra papers use different combinations and reach different conclusions about similar architectures.  Reporting Eq.~\ref{eq:decomp} on own-climatology anomalies alongside the per-cell collapse fraction separates collapse from over-dispersion from decorrelation in a single diagnostic.  Seed variability reinforces the need for multi-seed reporting: \texttt{thermo+dyn} is reproducible across seeds ($\sigma_f/\sigma_o$ std $\le 0.03$), but \texttt{thermo} is not ($1.30 \pm 0.12$ at 1050~m; $1.17 \pm 0.11$ at 6000~m), and a single-seed evaluation~\citep{bouthillier2021variance} would report one sign of the amplitude error as if it were a property of the model. Neither intervention raises $\rho$ above 0.37 below the thermocline.

\paragraph{Limitations.}
(i)~All empirical results concern one emulator family (Samudra) trained on one parent model (OM4); we make no claim about other ocean emulators, other parent models, or atmospheric emulators.
(ii)~\texttt{v2} is one checkpoint with both a wider backbone and a different loss; we cannot attribute its behavior to either change alone.  \citet{samudra2} report that width alone degrades intermediate salinity.
(iii)~Per-cell collapse fractions and maps (Appendix Table~\ref{tab:cells}, Figure~\ref{fig:percell_maps}) are from seed~1 only.
(iv)~We evaluate potential temperature only; salinity and velocity may show different decomposition profiles.

\section{Conclusion}

We applied the Murphy decomposition to Samudra's 8.2-year rollouts at every depth.  The correlation term dominates the deep anomaly error, while per-cell mean bias is a comparable contributor to total error. Collapse and over-dispersion coexist spatially, and which one an evaluation reports depends on how it weights the ocean. Velocity inputs and Samudra~2 change the amplitude of deep variability but do not consistently improve its correlation with the reference.

\bibliographystyle{plainnat}
\bibliography{references}

@article{murphy1988skill,
  author  = {Murphy, Allan H.},
  title   = {Skill Scores Based on the Mean Square Error and Their
             Relationships to the Correlation Coefficient},
  journal = {Monthly Weather Review},
  volume  = {116},
  number  = {12},
  pages   = {2417--2424},
  year    = {1988},
  doi     = {10.1175/1520-0493(1988)116<2417:SSBOTM>2.0.CO;2}
}

@article{gupta2009decomposition,
  author  = {Gupta, Hoshin V. and Kling, Harald and Yilmaz, Koray K. and
             Martinez, Guillermo F.},
  title   = {Decomposition of the Mean Squared Error and {NSE} Performance
             Criteria: Implications for Improving Hydrological Modelling},
  journal = {Journal of Hydrology},
  volume  = {377},
  number  = {1--2},
  pages   = {80--91},
  year    = {2009},
  doi     = {10.1016/j.jhydrol.2009.08.003}
}

@article{taylor2001diagram,
  author  = {Taylor, Karl E.},
  title   = {Summarizing Multiple Aspects of Model Performance in a Single
             Diagram},
  journal = {Journal of Geophysical Research: Atmospheres},
  volume  = {106},
  number  = {D7},
  pages   = {7183--7192},
  year    = {2001},
  doi     = {10.1029/2000JD900719}
}

@article{samudra1,
  author  = {Dheeshjith, Surya and Subel, Adam and Adcroft, Alistair and
             Busecke, Julius and Fernandez-Granda, Carlos and Gupta, Shubham
             and Zanna, Laure},
  title   = {Samudra: An {AI} Global Ocean Emulator for Climate},
  journal = {Geophysical Research Letters},
  volume  = {52},
  number  = {10},
  pages   = {e2024GL114318},
  year    = {2025},
  doi     = {10.1029/2024GL114318}
}

@article{samudra2,
  author  = {Yuan, Yuan and Rusak, Jesse and Merose, Alexander and Subel, Adam
             and Perezhogin, Pavel and Adcroft, Alistair and
             Fernandez-Granda, Carlos and Zanna, Laure},
  title   = {Samudra 2: Scaling Ocean Emulators across Resolutions},
  journal = {arXiv preprint arXiv:2606.02610},
  year    = {2026},
  doi     = {10.48550/arXiv.2606.02610}
}

@inproceedings{bouthillier2021variance,
  author    = {Bouthillier, Xavier and Delaunay, Pierre and Bronzi, Mirko and
               Trofimov, Assya and Nichyporuk, Brennan and Szeto, Justin and
               Sepah, Naz and Raff, Edward and Madan, Kanika and Voleti, Vikram
               and Ebrahimi Kahou, Samira and Michalski, Vincent and Serdyuk,
               Dmitriy and Arbel, Tal and Pal, Chris and Varoquaux, Ga{\"e}l
               and Vincent, Pascal},
  title     = {Accounting for Variance in Machine Learning Benchmarks},
  booktitle = {Proceedings of Machine Learning and Systems (MLSys)},
  year      = {2021},
  note      = {arXiv:2103.03098}
}

@article{agarwal2026correlation,
  author  = {Agarwal, Niraj and Smith, Timothy A. and Frolov, Sergey and
             Slivinski, Laura C.},
  title   = {Skillful Global Ocean Emulation and the Role of
             Correlation-Aware Loss},
  journal = {arXiv preprint arXiv:2604.18727},
  year    = {2026},
  doi     = {10.48550/arXiv.2604.18727}
}

\newpage
\appendix
\raggedbottom

\section{Timescale and per-cell diagnostics}

\begin{figure}[H]\centering
\includegraphics[width=0.9\linewidth]{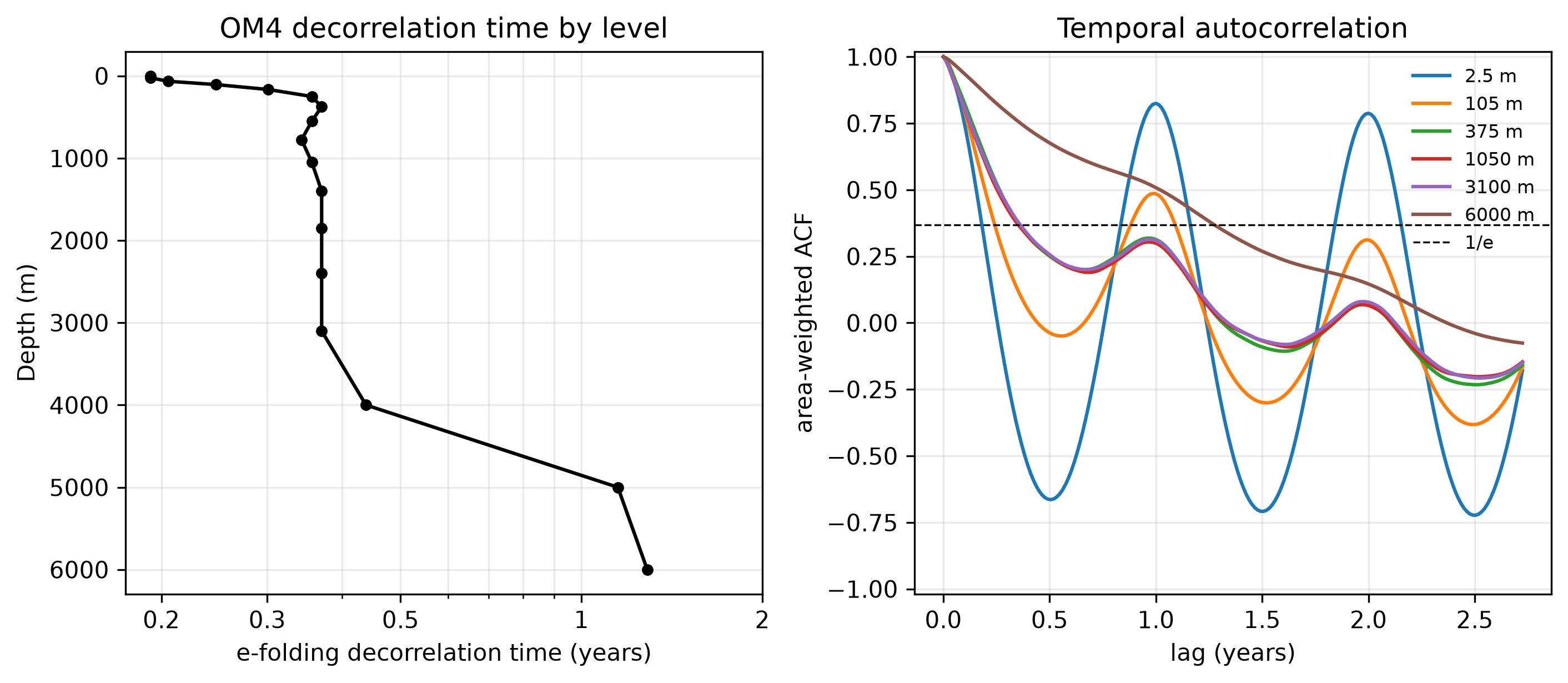}
\caption{Left: area-weighted e-folding decorrelation time of OM4
temperature by level.  Right: autocorrelation at six levels.
Decorrelation time plateaus from 375 to 3100~m at 125 to 135~days.}
\label{fig:decorr}
\end{figure}

\begin{figure}[H]\centering
\includegraphics[width=0.9\linewidth]{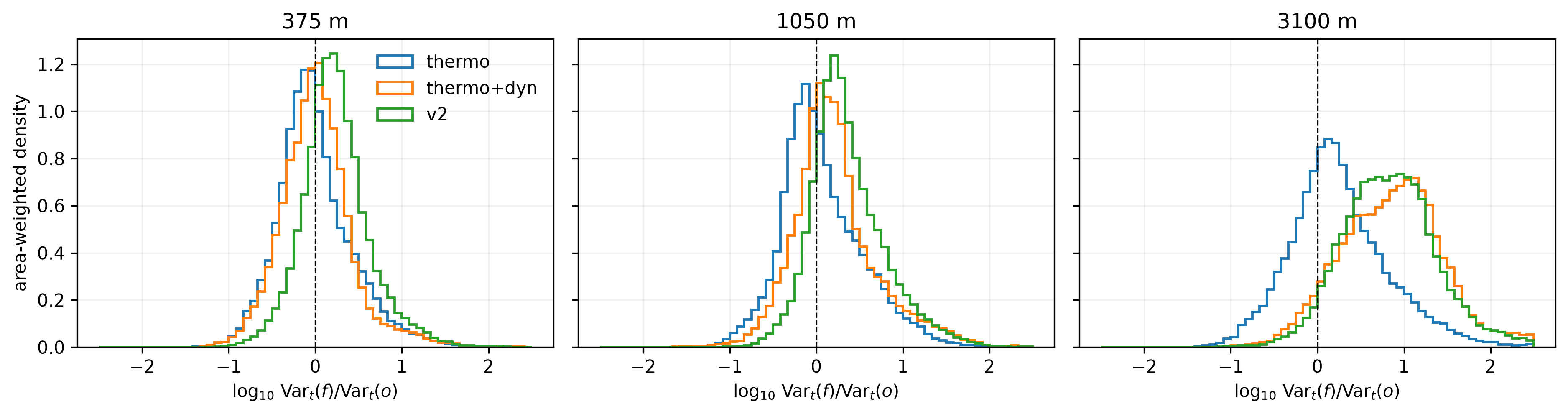}\\[3pt]
\includegraphics[width=0.9\linewidth]{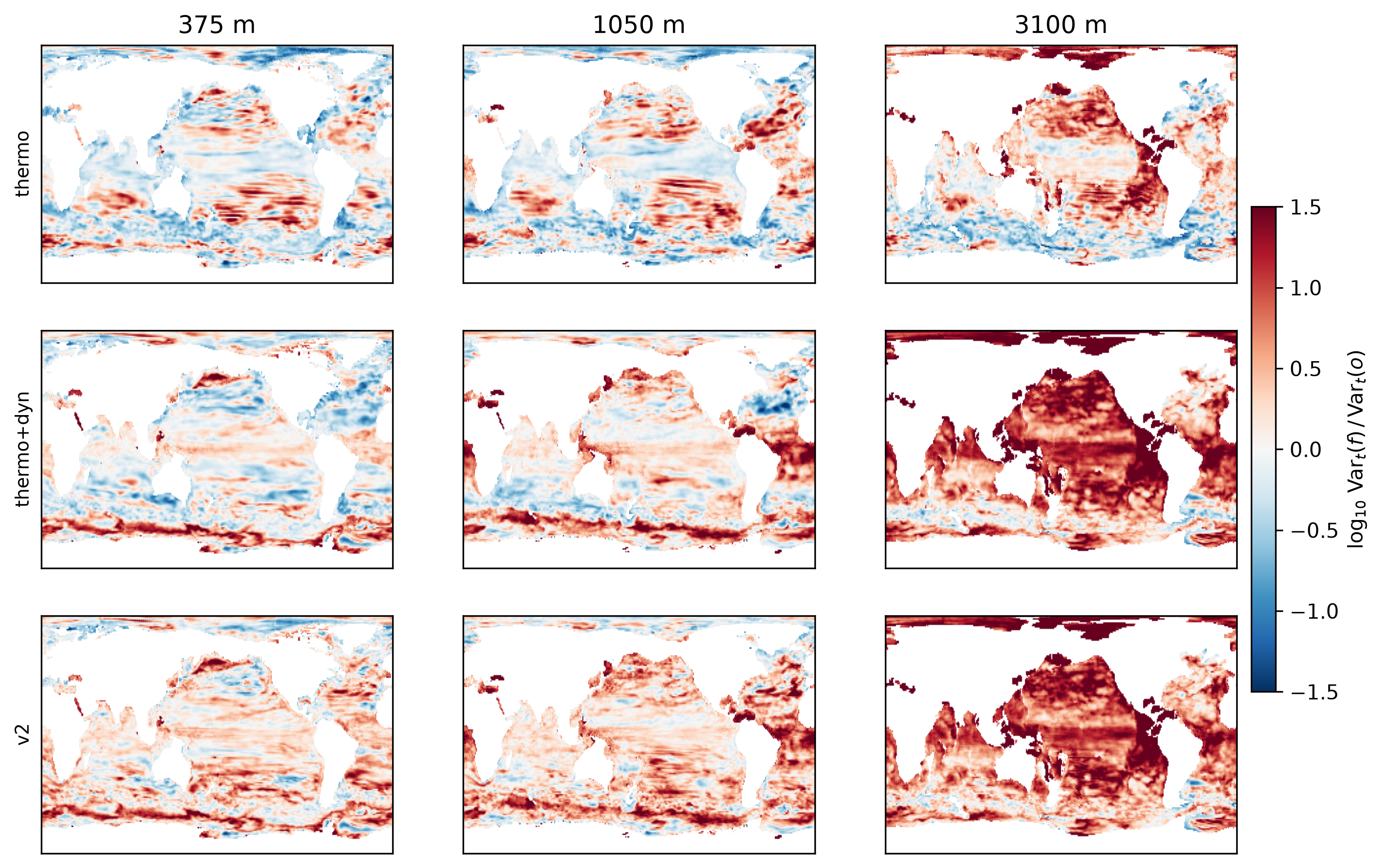}
\caption{Per-cell $\log_{10}(\text{Var}_t(f)_i/\text{Var}_t(o)_i)$ at
375, 1050, and 3100~m for seed~1.  Top: area-weighted histograms.
Bottom: maps (red = over-dispersed, blue = under-dispersed).}
\label{fig:percell_maps}
\end{figure}

\begin{table}[H]
\centering\small
\begin{tabular}{@{}l rrr@{}}
\toprule
& 375~m & 1050~m & 3100~m \\
\midrule
thermo     & 56\% & 51\% & 33\% \\
thermo+dyn & 50\% & 33\% & \phantom{0}7\% \\
v2         & 25\% & 17\% & \phantom{0}5\% \\
\bottomrule
\end{tabular}
\caption{Area-weighted fraction of cells with local temporal-variance
collapse ($\text{Var}_t(f)_i < \text{Var}_t(o)_i$), seed~1.}
\label{tab:cells}
\end{table}

\section{Decomposition profiles and seed spread}

\begin{figure}[H]\centering
\includegraphics[width=\linewidth]{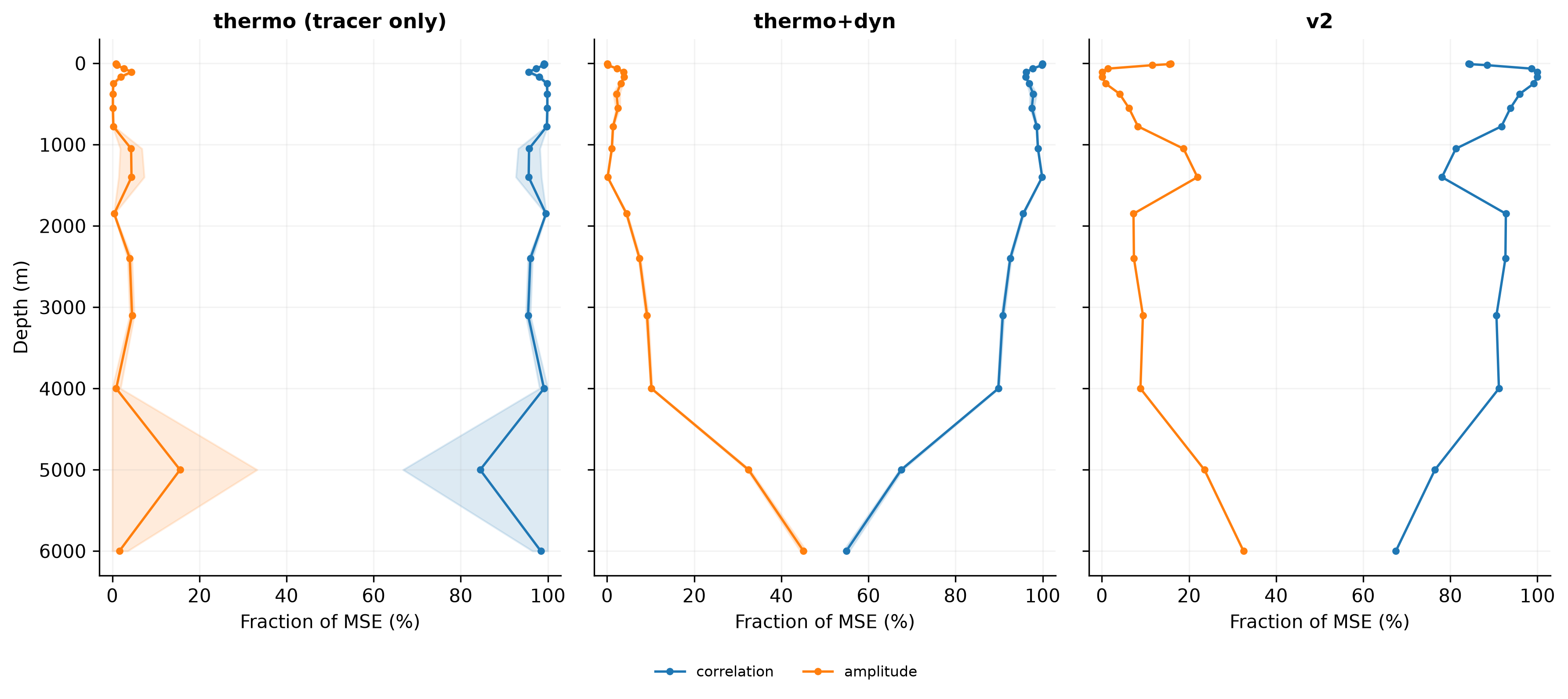}
\caption{Own-climatology decomposition at all depths.  Bands are $\pm
1$ std over five seeds.}
\label{fig:decomp}
\end{figure}

\begin{figure}[H]\centering
\includegraphics[width=\linewidth]{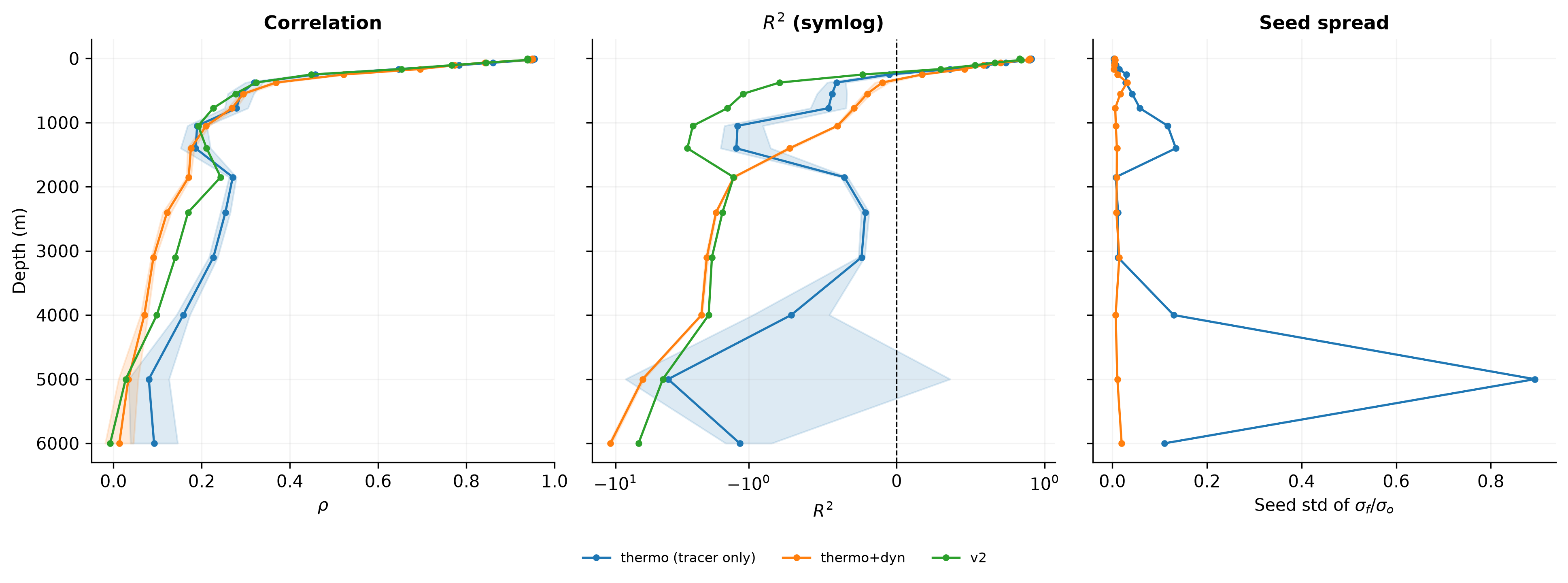}
\caption{Own-climatology diagnostics by depth.  Left: correlation
$\rho$.  Middle: $R^2$ (symlog).  Right: seed std of
$\sigma_f/\sigma_o$ for \texttt{thermo} and \texttt{thermo+dyn}
(\texttt{v2} has one checkpoint).  Bands are $\pm1$ std over five seeds.}
\label{fig:extra}
\end{figure}

\section{Bias fraction and full-field decomposition}

\begin{table}[H]
\centering\small
\setlength{\tabcolsep}{4pt}
\begin{tabular}{@{}l rrr rrr rrr@{}}
\toprule
& \multicolumn{3}{c}{MSE, def.\ (b)} & \multicolumn{3}{c}{MSE, def.\ (c)}
& \multicolumn{3}{c}{Bias frac.} \\
\cmidrule(lr){2-4}\cmidrule(lr){5-7}\cmidrule(lr){8-10}
Depth & th & +dyn & v2 & th & +dyn & v2 & th & +dyn & v2 \\
\midrule
105~m  & .386 & .402 & .536 & .253 & .264 & .302 & 35\% & 34\% & 44\% \\
375~m  & .153 & .143 & .271 & .080 & .062 & .102 & 48\% & 57\% & 63\% \\
1050~m & .028 & .028 & .061 & .016 & .010 & .026 & 43\% & 63\% & 57\% \\
3100~m & 7.7e-4 & 2.1e-3 & 2.6e-3 & 3.9e-4 & 9.7e-4 & 9.1e-4
       & 50\% & 53\% & 65\% \\
6000~m & 2.7e-4 & 8.9e-4 & 6.8e-4 & 6.5e-5 & 3.6e-4 & 2.3e-4
       & 76\% & 60\% & 66\% \\
\bottomrule
\end{tabular}
\caption{MSE (K$^2$) under definitions (b) and (c) and the bias
fraction $1 - \text{MSE}_{(c)}/\text{MSE}_{(b)}$.  Seed means.}
\label{tab:bias}
\end{table}

\begin{table}[H]
\centering\small
\setlength{\tabcolsep}{4pt}
\begin{tabular}{@{}l rrr rrr rrr@{}}
\toprule
& \multicolumn{3}{c}{thermo} & \multicolumn{3}{c}{thermo+dyn}
& \multicolumn{3}{c}{v2} \\
\cmidrule(lr){2-4}\cmidrule(lr){5-7}\cmidrule(lr){8-10}
Depth & Bias & Amp & Corr & Bias & Amp & Corr & Bias & Amp & Corr \\
\midrule
105~m  & 34 & 3 & 63 & 34 & 2  & 63 & 44 & 0  & 56 \\
375~m  & 48 & 0 & 52 & 57 & 1  & 42 & 63 & 2  & 36 \\
1050~m & 43 & 3 & 54 & 63 & 0  & 37 & 57 & 8  & 35 \\
3100~m & 50 & 2 & 48 & 53 & 4  & 43 & 65 & 3  & 32 \\
6000~m & 76 & 0 & 24 & 59 & 18 & 22 & 66 & 11 & 23 \\
\bottomrule
\end{tabular}
\caption{Three-way split of reference-climatology MSE (definition~b),
in percent.  For each run, bias is $1 - \text{MSE}_{(c)}/\text{MSE}_{(b)}$
and amplitude and correlation are the definition-(c) shares scaled by
$(1-\text{bias})$; values are then averaged over seeds, so the bias
column can differ from Table~\ref{tab:bias} by one point.}
\label{tab:threeway}
\end{table}

\begin{table}[H]
\centering\small
\setlength{\tabcolsep}{4pt}
\begin{tabular}{@{}ll rrr r r@{}}
\toprule
Depth & Config & Bias\,\% & Amp\,\% & Corr\,\% & $\sigma_f/\sigma_o$ & $R^2$ \\
\midrule
\multirow{3}{*}{105~m}
  & thermo     & 0.7 & 0.1 & 99.1 & 1.002 & 0.995 \\
  & thermo+dyn & 0.7 & 1.4 & 97.8 & 1.009 & 0.995 \\
  & v2         & 0.2 & 0.6 & 99.1 & 1.007 & 0.993 \\
\midrule
\multirow{3}{*}{3100~m}
  & thermo     & 0.0 & 0.5 & 99.4 & 0.998 & 0.999 \\
  & thermo+dyn & 0.7 & 5.9 & 93.4 & 1.011 & 0.998 \\
  & v2         & 0.1 & 0.1 & 99.8 & 0.998 & 0.997 \\
\midrule
\multirow{3}{*}{6000~m}
  & thermo     & 17.7 & 7.4 & 74.9 & 1.010 & 0.999 \\
  & thermo+dyn & 2.0 & 23.9 & 74.1 & 1.034 & 0.995 \\
  & v2         & 2.1 & 0.7 & 97.2 & 0.995 & 0.996 \\
\bottomrule
\end{tabular}
\caption{Full-field decomposition (definition~a), seed means.  $R^2
> 0.98$ everywhere because the climatological pattern dominates
$\sigma_o$.}
\label{tab:full}
\end{table}

\end{document}